# Evaluating Tranquillitatis in Omega-1B: Whole-Book Prediction and Exact Recall with 2 KiB of State per Stream

*A Recurrent Architecture for Bounded-State Long-Context Modeling*

**Yide Lin** **WhiteMoonsoil Ω-Lab Research Team**

Jilin WhiteMoonsoil Technology Co., Ltd.

## Abstract

We evaluate whole-book prediction and exact recall in Omega-1B, which retains 2 KiB of history per stream. Between 2 billion and 10 billion continuation targets, pooled loss fell from 2.71052 to 2.33277 bits per byte (BPB) on 100 PG-19 test books and from 2.72016 to 2.33394 on 24 screened books. Every book improved. On 1,283 reserved LAMBADA examples, exact completions rose from zero to one. The last 32 tokens sufficed for that answer. Changing a digit 4,096 tokens before a query altered the output distribution in all 144 synthetic pairs. The later model answered both versions correctly in zero pairs on its own and 112 pairs with explicit records. In a separate comparison, six models with about 2.55 million parameters each saw the same 524,288 training targets. On 192 new documents, Omega and RWKV-7 had the two lowest pooled BPB values (2.6121 and 2.6532).

## 1 Introduction

Two passages give different numbers for the same person. Asked for that number, a model may assign higher probability to the new value and still give the same answer twice. How much of the earlier text can we recover from the state that the model carries forward?

We extend earlier reports on Omega-1B by comparing two checkpoints on whole books and on exact word completion. The model has about one billion parameters. The labels 2B and 10B count additional training targets [24, 25].

### 1.1 What counts toward the memory budget?

At each step, Tranquillitatis reads token $x_t$ and previous state $s_{t-1}$. It produces a new state $s_t$ and scores $\ell_t$ for the next token [1, 15].

$$(s_t, \ell_t) = F_\theta(s_{t-1}, x_t) \quad (1)$$

The shared weights $\theta$ serve all streams. Each native stream carries 2,048 bytes of history between steps. We account separately for weights, workspace, temporary tensors and any additional storage.

Longer inputs require more steps. The native state keeps its size as the stream grows. RWKV-7 and Mamba-2 also support bounded recurrent histories [1, 12, 17, 20].

### 1.2 Prediction, sensitivity and recall

We measure prediction by the probability assigned to the observed text, sensitivity by the change in scores after an edit, and exact recall by the answer to a query. Section 3 relates these measures to the state and its readout.

### 1.3 Separating the model from its aids

We use “native” for the recurrent model with its own output layer. Breccia compresses the state after each step. Flumen adjusts the readout with shared statistics. DeltaRegister adds explicit storage. A separate task-trained variant exposes a memory matrix for intervention [1, 2, 4, 7].

### 1.4 What counts as a correct answer?

The assisted system in Section 6 answered 2,400 of 2,592 questions correctly (92.59%). We also scored each group of 36 related questions as a unit. The system answered every question correctly in 56 of 72 groups (77.78%).

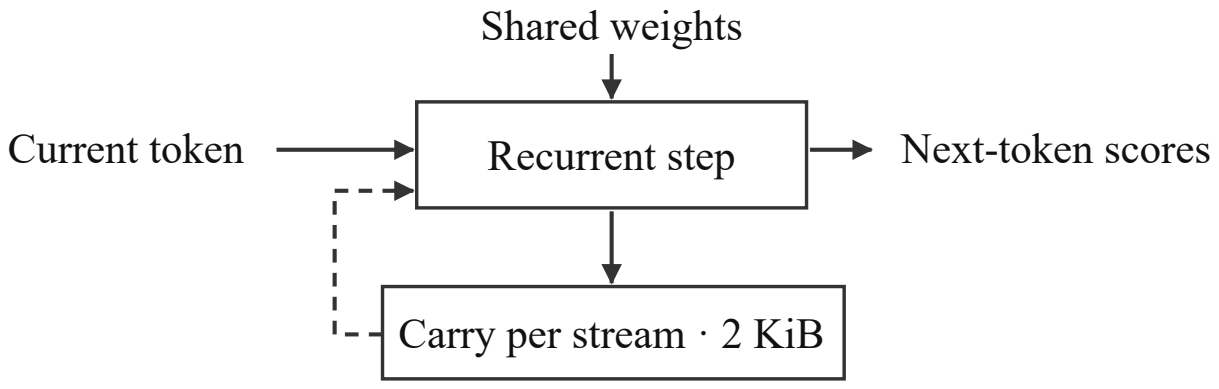

**Figure 1.** One decoding step for one stream. Weights are shared across streams. The dashed path carries state into the next step. Only observable quantities are shown.

### 1.5 Comparison design

Table 2 compares six small models on the same training targets. Sections 7 and 8 compare two checkpoints of Omega-1B. The small Omega uses 512 bytes per stream. The 2 KiB budget in the title applies to Omega-1B.

We chose pooled BPB on 192 new documents as the primary outcome. We also repeated earlier document, whole-book and completion tests with the same six selected models. The two loss units in Table 2 describe the same predictions.

These measurements separate three costs. Retained state determines how storage grows with the number of streams. Peak allocation includes shared weights and temporary tensors. Step and block throughput measure how quickly the implementation consumes the supplied tokens.

# 2 Training budgets and comparison design

Table 1 tracks the 1,000,335,360-parameter model. Each milestone counts billions of valid next-token targets since the same starting checkpoint. The full-width subtotal includes an earlier segment of 83,912,896 targets.

**Table 1.** Omega-1B training history. Both counts refer to targets predicted during training.

| Checkpoint | Continuation | Full-width subtotal | Evaluation in this report |
| --- | ---: | ---: | --- |
| Starting checkpoint | 0 | 83,912,896 | End of preceding full-width segment |
| 2B milestone | 2,000,000,000 | 2,083,912,896 | Whole books, compression and completion |
| 5B milestone | 5,000,000,000 | 5,083,912,896 | Passages, readouts and inference |
| 6B milestone | 6,000,000,000 | 6,083,912,896 | Passages and agreement tests |
| 10B milestone | 10,000,000,000 | 10,083,912,896 | Whole books, passages and recall |

We verified the continuation using training counters and parent-weight fingerprints. Training resumed from saved weights and optimizer state, using BF16 on Chinese and English text, stories, code and mathematics. The subtotal excludes an earlier 500M-target stage at a smaller size. We report task-specific adaptations separately [1, 6, 22].

## 2.1 Six small language models on the same target sequence

Each run started from scratch and predicted the same 524,288 training targets in 512 updates. Each family received 28 runs for selection on 384 development windows. The selected systems differ in architecture and training settings (Appendix B).

**Table 2.** Results for three seeds, except for timing and the 32-stream peak (one seed). Bold marks the best unrounded values, including ties. GLA denotes gated linear attention. Gated ΔNet denotes Gated DeltaNet.

| Measure | Omega | Transformer | Mamba-2 | RWKV-7 | GLA | Gated ΔNet |
| --- | ---: | ---: | ---: | ---: | ---: | ---: |
| **A. Model size and new documents · 192 windows** | | | | | | |
| Parameters | 2,552,960 | 2,552,960 | 2,552,416 | 2,552,960 | 2,553,152 | 2,553,296 |
| Loss, nats/token ↓ | **5.5212** | 5.9960 | 5.7880 | 5.6082 | 5.9659 | 5.8528 |
| Pooled BPB ↓ | **2.6121** | 2.8367 | 2.7383 | 2.6532 | 2.8225 | 2.7689 |
| Stories, BPB ↓ | **1.5605** | 1.8288 | 1.6511 | 1.6031 | 1.7771 | 1.6691 |
| Chinese, BPB ↓ | **3.9697** | 4.1683 | 4.1556 | 4.0397 | 4.2127 | 4.2177 |
| English, BPB ↓ | **2.5025** | 2.7068 | 2.6137 | 2.5186 | 2.6802 | 2.6308 |
| **B. Earlier documents · domain rows refer to the 102-window set** | | | | | | |
| Prior 192, BPB ↓ | **2.5659** | 2.7907 | 2.6881 | 2.6039 | 2.7734 | 2.7186 |
| Prior 102, nats/token ↓ | **5.1334** | 5.7269 | 5.4769 | 5.2399 | 5.6803 | 5.5277 |
| Prior 102, BPB ↓ | **2.3435** | 2.6144 | 2.5003 | 2.3921 | 2.5932 | 2.5235 |
| Stories, BPB ↓ | **1.5538** | 1.8106 | 1.6465 | 1.5841 | 1.7671 | 1.6612 |
| Chinese, BPB ↓ | **3.0075** | 3.3619 | 3.2747 | 3.1166 | 3.3645 | 3.3249 |
| English, BPB ↓ | **2.4926** | 2.7025 | 2.6112 | 2.5045 | 2.6808 | 2.6183 |
| **C. Whole book · Devil’s Ford** | | | | | | |
| Continuous, BPB ↓ | **3.1908** | 3.5724 | 3.2569 | 3.2045 | 3.3576 | 3.2929 |
| Reset every 128, BPB ↓ | **3.2130** | 3.4678 | 3.2732 | 3.2273 | 3.3712 | 3.3001 |
| Final state per stream ↓ | **512 B** | 100.9 MiB | 214 KiB | 34 KiB | 16 KiB | 41 KiB |
| Book peak, MiB ↓ | **50.167** | 184.010 | 50.986 | 50.199 | 50.183 | 50.209 |
| **D. Forward throughput in tokens/s and peak allocation** | | | | | | |
| Step, 1 stream ↑ | 267 | 212 | 131 | 216 | **318** | 225 |
| Step, 32 streams ↑ | 8,147 | 6,683 | 3,931 | 3,849 | **10,279** | 6,817 |
| Block, 32 streams ↑ | 491,510 | **666,873** | 178,495 | 37,092 | 528,468 | 350,862 |
| 32-stream peak, MiB ↓ | **172.060** | 189.900 | 326.412 | 174.961 | 176.901 | 178.465 |
| **E. LAMBADA · 1,283 passages per seed** | | | | | | |
| Full hits / 3,849 ↑ | 0 | 0 | 1 | **2** | 0 | 0 |
| With candidates, % ↑ | 27.20 | 27.46 | 27.93 | 28.11 | 28.29 | **28.35** |

The primary score pools 37,472 target bytes. We scored 64 tokens after a 128-token prefix on 64 documents per domain. Omega averaged 0.04115 fewer bits per byte than the closest model, RWKV-7. All five paired 99% intervals for Omega minus each reference were below zero (Appendix B).

We read one book continuously and with resets every 128 tokens. Final state counts retained tensor storage. The peak is the largest PyTorch allocation across the three continuous runs, including weights and workspace.

Full hits count target token sequences across three runs of the same passages. We did not test the following word boundary. The candidate lists use additional storage. Appendix C gives the timing and recall controls [26].

# 3 GDHT and limits on recovery

We use GDHT to ask which histories can share a state while preserving the answers to future queries. The answer depends on what we observe. Two states can yield different scores and still select the same token [8].

## 3.1 Proposition 1. Closure under a common continuation

Let $F$ be a transition, $h$ a summary and $u$ an input. Suppose the legal domain is invariant and a transition $M$ on summaries satisfies (2). Two histories with the same initial summary have identical summaries after every common legal input sequence [8].

$$h(F(x, u)) = M(h(x), u) \quad (2)$$

In Case 01, removing one variable from a summary of component counts can make the same counts (2, 2) evolve to either (1, 2) or (2, 1). For a language model, suppose we choose the current top token as the summary. Two histories with the same top token now and different top tokens after a common continuation would refute closure for that summary [8].

## 3.2 Proposition 2. Simultaneous versus shared recovery

Fix a controller on an invariant domain. Two natural-valued ranks start at $d$ and $k$. If every legal transition reduces each positive rank by at least one, preserves zero, and zero implies the respective goal, then both goals hold from time $\max(d, k)$ onward. If only their sum descends while positive and remains zero thereafter, $d + k$ gives an upper bound. For two queues with no arrivals and one work-conserving server, remaining work is exactly $\max(0, d + k - t)$. Two steps are needed from (1, 1), contradicting a one-step parallel bound [8].

Lean 4 checked the nine theorems in the public Case 02 source. The descent condition concerns observable ranks and must hold at every legal transition [8].

## 3.3 Predictive information and readout error

Fix a data distribution. Let $X$ be full history, $S=f(X)$ the frozen summary, $Y$ the next token and $q$ a readout on $S$. Assume $q$ is positive on the true conditional support and use base-two logarithms. Equation (3) decomposes the excess log loss over the full-history optimum [21].

$$\mathbb{E}[-\log_2 q(Y|S)] - H(Y|X)$$

$$= I(Y; X|S) + \mathbb{E}_S D_{\mathrm{KL},2}\left(P_{Y|S} \parallel q_{Y|S}\right). \quad (3)$$

The first term measures predictive information missing from $S$. The second measures readout mismatch given $S$. The identity is per token. When we change the readout for the same frozen state on the same data, the first term stays fixed. The change in loss then measures the change in the second term [21].

## 3.4 A finite-state bound on joint recovery

Let one of $K$ equally likely records be encoded in $m$ bytes. The decoder receives only the state and a fixed query. Shared resources are independent of the record. Each state lets a deterministic decoder identify at most one record correctly, giving (4). For three independent uniform seven-digit strings, leading zeros allowed, $K = 10^{21}$. The bound on recovering all three is 1.845% at 8 bytes. At 2 KiB the same calculation gives the trivial bound of 100% [21].

$$P_{\mathrm{exact}} \leq \min\left(1, \frac{2^{8m}}{K}\right). \quad (4)$$

## 3.5 Equivalence under segmentation

For a single stream with fixed parameters, carrying the complete state across a segment boundary preserves the final state and prediction scores of the uninterrupted run. We verified this property of the mathematical specification in Lean 4. Section 9 examines finite-precision implementations separately.

## 3.6 Which histories must remain distinct?

Classical work on sequential machines and learning from queries motivates the following test. Two histories are equivalent for a deterministic task if their outputs agree after every finite continuation, including the empty one [27, 28].

For a set of probes that includes the empty continuation, probe agreement identifies these classes exactly if and only if it survives every common next action on reachable states. We checked this criterion in Lean 4. Separately, exhaustive checks on three synthetic tasks, each with nine possible current outputs, gave minima of 9, 65 and 457 states for all future answers. These minima apply to those tasks. In Omega, eight prefixes followed by the same 256 tokens yielded different score vectors but a common top choice.

# 4 Natural-text prediction and state interventions

## 4.1 Whole books, passages and units of analysis

At the 2B and 10B milestones we reset the state at each PG-19 book boundary. The 100 books contain 14,772,536 targets and 41,289,101 UTF-8 bytes. The longest spans 1,667,685 tokens. Section 7 reports the paired results [1, 7, 10].

For summed negative log likelihood $L$ in natural units and $B$ target UTF-8 bytes, $\mathrm{BPB} = L/(B \ln 2)$. Token perplexity depends on the tokenizer. Passage comparisons below use identical target bytes within each panel.

A whole-book score includes every target in the book, with the state carried across segment boundaries. A passage score covers the target bytes in a selected excerpt.

For whole books we sum loss and byte counts before division. For passage comparisons we pair checkpoints within books and resample books so that predictions from the same book stay together. The eight-book compression panel and the 12-book passage panel use different selections [1, 2].

## 4.2 A paired comparison across training milestones

**Table 3.** Matched CPU BF16 evaluation. Δ subtracts the preceding milestone.

| Stage | BPB ↓ | Δ BPB | Improved |
|---|---:|---:|---:|
| 2B | 1.66868 | — | — |
| 5B | 1.57545 | −0.09323 | 11/12 |
| 6B | 1.58249 | +0.00704 | 5/12 |

All three CPU runs accumulated FP32 loss on the same 2,956 target bytes from 12 books. Book-paired 95% intervals for changes in BPB were [−0.11267, −0.07099] from 2B to 5B and [−0.00897, +0.02331] from 5B to 6B. The latter interval includes zero. Table A1 gives the per-book sums.

## 4.3 Compressing the carry at every step

The weights are frozen at the 2B checkpoint. Each carry is compressed before the next token, so errors can propagate throughout the prefix. The short panel contains one passage from each of 48 books. A second panel uses eight different books, consumes a 4,096-token prefix, and teacher-forces the continuation. Within a panel, all budgets score identical bytes. Table 4 reports all eight budgets. Figure 2 shows how loss rises near the low-budget end [2].

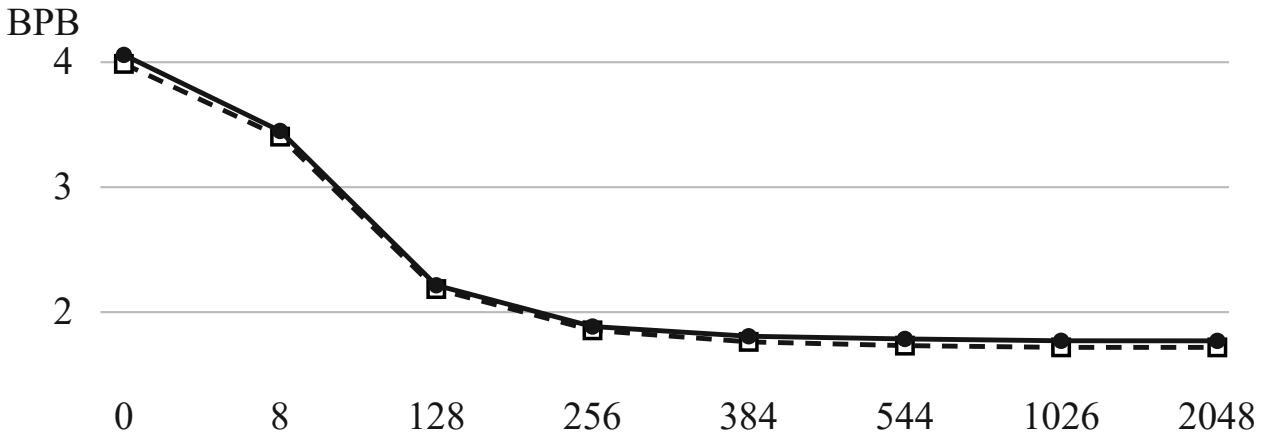

**Figure 2.** Prediction loss under per-step compression. The horizontal axis lists per-stream budgets in bytes at categorical intervals. The vertical axis shows BPB. Open squares denote short passages and filled circles denote the 4,096-token prefix. The panels score different targets.

**Table 4.** Carry bytes, shared calibration bytes and matched loss. Both loss columns are BPB.

| Carry B | Shared B | Short | 4,096 prefix |
|---|---:|---:|---:|
| 2,048 | 0 | 1.7180 | 1.7702 |
| 1,026 | 0 | 1.7182 | 1.7708 |
| 544 | 0 | 1.7322 | 1.7856 |
| 384 | 16,384 | 1.7622 | 1.8071 |
| 256 | 8,192 | 1.8545 | 1.8849 |
| 128 | 4,096 | 2.1847 | 2.2149 |
| 8 | 2,816 | 3.4045 | 3.4501 |
| 0 | 0 | 3.9868 | 4.0584 |

For N streams, the retained history and calibration table occupy $Ns + C$ bytes, where s is the per-stream budget and C the shared table size. Compared with 2,048 bytes per stream, the 384-byte configuration saves space from 10 streams onward, and the eight-byte configuration from two. On the long-prefix panel, BPB rose from 1.7702 at 2,048 bytes to 3.4501 at eight bytes and 4.0584 after reset. We account for weights, activations and workspace separately [2].

## 4.4 Matched passages at 6B and 10B

Table 5 uses matched target bytes. The rows cover 192 passages (36,514 bytes), 256 bilingual passages (50,042 bytes), 177 of those screened against available training text (35,310 bytes) and 24 book excerpts (138,195 bytes). The enhanced system uses the same 10B weights with auxiliary storage.

**Table 5.** BPB on matched targets within each row.

| Collection | 6B native | 10B native | 10B enhanced |
|---|---:|---:|---:|
| Three domains | 1.35285 | 1.33868 | 1.26700 |
| New bilingual set | 1.53152 | 1.48355 | 1.43149 |
| Screened subset | 1.50292 | 1.46587 | 1.40690 |
| Book excerpts | 1.57938 | 1.51254 | 1.48549 |

On the screened subset, native loss decreased by 0.0370 BPB from 6B to 10B. With the 10B weights fixed, enhancement reduced loss by a further 0.0590 BPB (4.02%). The 95% interval for the difference was [−0.0732, −0.0463] BPB. Loss fell on 139 of 177 passages. Top-choice token accuracy rose from 40.23% to 42.13%.

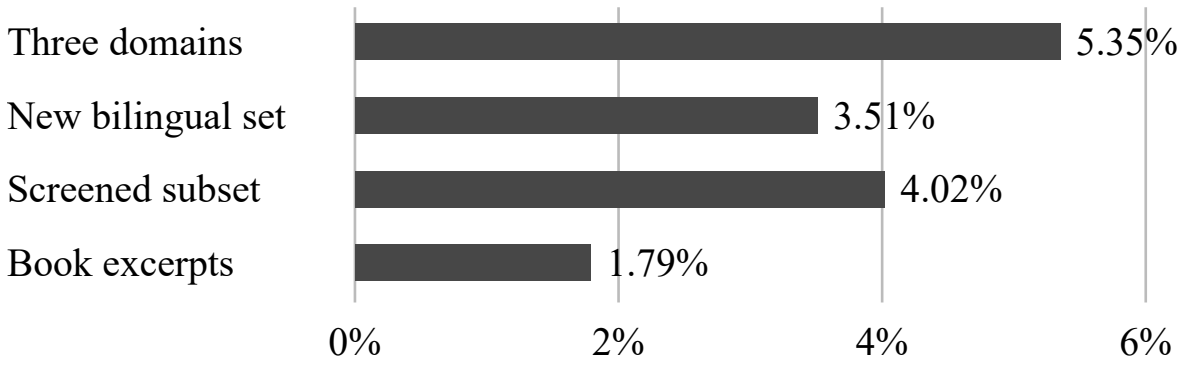

**Figure 3.** Relative BPB reduction with the 10B weights held fixed, measured against native predictions.

On the three-domain panel, mean negative log likelihood fell from 2.75727 to 2.60964 nats per token. Both units give the same relative reduction of 5.35% on these passages. The change on book excerpts was 1.79%.

## 4.5 Shorter contexts and earlier evidence

Across 62 WikiText-103 articles (381,845 targets), continuous state scored 102.53 perplexity versus 104.92 with resets every 256 inputs. All 61 articles reaching a reset improved. A separate control on 58 articles held the last 256 tokens fixed, replaced the earlier 768 and scored the same final 64 targets. Original minus swapped-prefix loss was +0.00023 nat/token (article-paired 95% interval −0.00044 to +0.00088) [1, 7, 11].

# 5 Readouts, memory and language behavior

## 5.1 Readout gains with frozen recurrence

Flumen adjusts predictions at the frozen 5B-stage checkpoint. Each stream retains 2 KiB of history, with a separate 64 MiB shared table. Each row in Table 6 compares identical targets. The book confirmation panel contains one passage from each of 24 additional PG-19 books (25,559 target bytes). The book calibration was then applied unchanged to 24 RFC documents [4, 7].

**Table 6.** Locked calibration within and across domains.

| Target panel | Original BPB | Frequency-only BPB | Flumen BPB |
|---|---:|---:|---:|
| PG-19 · 24 books | 1.61200 | 1.59852 | 1.58522 |
| RFC · 24 documents | 1.66901 | 1.68032 | 1.72825 |

Flumen reduced loss on all 24 book passages. The pooled reduction was 0.02678 BPB (book-bootstrap 95% interval 0.01999–0.03479). Loss rose on all 24 RFCs. We screened the calibration text for 12-word matches to the targets. Pretraining overlap is unverified [3, 4, 7].

The reversal illustrates how readout error in (3) depends on the data distribution. On 24 other excerpts, an extra 129 bytes per stream changed loss from 1.65093 to 1.64558 BPB (19/24 improved). Using context from another book gave 1.65223. At 1,024 streams, the 64 MiB table averages 64 KiB per stream. The 384-byte experiment in Table 4 uses a separate 16 KiB table [2, 4, 7].

## 5.2 Memory transplants under a fixed query

A task-trained variant read two name–number records. With the question fixed, we swapped memory matrices across paired contexts. Of 1,024 prompts, 586 had the correct seven-digit answer on the first line. After the swap, 380 of these 586 returned the donor number (64.8%, group-bootstrap 95% interval 59.1–70.3%). Zeroing the matrix yielded no correct original numbers [1, 7].

The 64.8% rate conditions on correct recall before the swap. Across all 1,024 prompts, 380 (37.1%) produced the original number before the swap and the donor number afterward [1, 7].

## 5.3 Explicit lookup versus native retrieval

On eight RULER tasks at nominal 8K context (32 prompts each), the model alone scored 0.00% and the system with DeltaRegister averaged 78.52%. Excluding four previously inspected prompts per task left 78.57% on 224 prompts. A wording control gave 256/256 on supported syntax and 0/256 on paraphrases. In a separate fixed-layout test, increasing history from 4 to 16 KiB raised hits from 7 to 93 on 96 paired prompts [5, 13, 14].

**Table 7.** Digit recovery after 4,096 filler tokens. Counts pool three runs of 40 prompts. Pairs require two correct ten-way choices.

| Model | Free / 120 | Ten / 120 | Pairs / 60 |
|---|---:|---:|---:|
| Omega | 6 | 10 | 0 |
| Transformer | 0 | 11 | 0 |
| Mamba-2 | 0 | 10 | 0 |
| RWKV-7 | 2 | 12 | 0 |
| GLA | 0 | 10 | 0 |
| Gated ΔNet | 0 | 12 | 0 |

Each pair differed by one digit. Eighteen other tokens followed the digit in addition to the filler. We used the full vocabulary and a ten-digit restriction. Explicit lookup solved all 20 pairs per run at gaps of 0, 128 and 4,096 filler tokens. Neither decoding rule solved a pair at any gap.

## 5.4 Grammatical number and verb preference

A number direction was fitted on 20 noun pairs in the frozen 2 KiB state and tested on 20 different pairs. At 5B, pluralizing the subject raised the relative odds of “are” in all 40 noun–phrase combinations, yet all 80 forced choices still favored “is” (40/80 correct). Targeted intervention exceeded an equal-length random intervention by +1.123 natural-log odds units, with a noun-paired 95% interval of [0.938, 1.279]. At 6B the estimate was +1.123 [0.932, 1.282] [5].

We then held the words fixed and reversed the number of the grammatical subject. At each checkpoint the odds moved in the predicted direction for 3 of 48 pairs [5, 8].

## 5.5 Updates and retention in assisted recall

At 10B an assisted system recovered digits on 256/256 fixed-format questions and 80/320 rephrasings in a separate test. In an earlier paired comparison, correct pairs rose from 132/256 to 148/256. Across phrasings the evidence for a gain was inconclusive.

On 96 groups testing updates and retention, the reference, V8 and V8.1 passed 52, 52 and 60. The V8.1 gain over the reference was 8.33 percentage points (paired 95% interval [−2.08, +18.75]).

## 5.6 Consistency across questions about two entities

On 64 other groups, three assisted systems shared the 10B base. A pass required correct answers for both entities in every instance and all three phrasings. Table 8 counts individual errors under one fixed phrasing.

**Table 8.** Two-entity update and retention errors and group passes.

| System | Update | Retention | Passes |
|---|---:|---:|---:|
| Reference | 140/256 | 24/256 | 29/64 |
| V8.1 | 124/256 | 10/256 | 29/64 |
| V8.2 | 124/256 | 10/256 | 29/64 |

Scores on ordinary text showed no further gain. Under the fixed phrasing, V8.2 made 16 fewer update errors and 14 fewer retention errors than the reference. Across all phrasings, each passed 13 groups the other missed, for a net difference of zero percentage points (95% interval [−15.63, +15.63]).

# 6 Exact recall after 4,096 intervening tokens

At 10B we compared four allocations of the same 2 KiB of history on controlled synthetic inputs. The assisted system (R18) uses part of that budget for explicit records. Shared parameters and workspace are counted separately. The whole-book tests in Section 7 use the native model.

**Table 9.** Exact answers on matched inputs. The first two scores concern two entities per case. The last two concern six people in a continuous stream. All entries are counts. Groups and streams pass only when every answer is correct.

| History available at prediction | Questions / 2,592 | Groups / 72 | People / 432 | Streams / 72 |
| --- | ---: | ---: | ---: | ---: |
| Assisted (R18) | 2,400 | 56 | 336 | 13 |
| Records disabled | 6 | 0 | 0 | 0 |
| Budget reassigned | 6 | 0 | 0 | 0 |
| Native | 0 | 0 | 0 | 0 |

## 6.1 Removing the records

Table 9 uses 72 groups of AI-generated English questions distinct from those in Table 8. Each tests updates to one entity amid unrelated numbers. We excluded exact matches to earlier material and kept the system fixed. Each group used 36 related questions, with a pass for 36 correct answers. We treat the group as the unit of analysis.

An answer counted as correct when the target was the unique highest-scoring token in the vocabulary of 8,192. We counted ties as errors. R18 answered 2,400 of 2,592 questions correctly (92.59%). Of the 24 groups in each domain, it passed 23 about people, 17 about objects and 16 about positions or allocations.

We replayed the records in sequence offline. With records disabled, we kept the recent context and left part of the budget unused. This gave six correct answers. Allocating the unused space to recurrence gave the same count. The native model used the full budget for recurrence and its own output layer, scoring 0/2,592.

When we restricted the choice to ten digits, all three systems without records chose 1 on every question. The correct answer was 1 in 192 cases.

## 6.2 Multiple people in one stream

We reused the sentence patterns to interleave information about six people. We then asked about each person from the same final state. R18 gave 336 correct answers out of 432 (77.78%) and answered all six questions correctly in 13 of 72 streams.

A second assisted system used a different form of task-specific memory at the same budget. It scored 2,394/2,592 on individual questions and passed 54/72 groups. On the six-person task it answered 333/432 questions correctly and passed 12/72 complete streams.

## 6.3 Changing one distant digit

We formed 144 pairs by changing one digit and keeping the later text and query fixed. The correct answer changed in every pair. We compared final states, next-token distributions and the two answers within each pair.

**Table 10.** Paired substitutions (144 pairs). State and Scores count changes in the final state and output distribution. TV is total variation distance between distributions. Both counts pairs with two correct answers.

| Condition | State | Scores | Mean TV | Both |
| --- | ---: | ---: | ---: | ---: |
| Assisted | 144 | 144 | 0.75501 | 112 |
| Disabled | 144 | 144 | 0.01877 | 0 |
| Reassigned | 144 | 144 | 0.01845 | 0 |
| Native | 144 | 144 | 0.01839 | 0 |

All 144 substitutions changed the native state and output distribution. The native model answered both versions correctly in 0/144 pairs and R18 in 112/144. In a post hoc control we replayed 144 identical pairs. All three systems without records reproduced the same states and distributions on identical inputs.

The native top choice changed in eight pairs. All eight involved a tie, so the number of switches between distinct, uniquely highest-scoring tokens was zero.

## 6.4 A cued single-digit test

In an exploratory test, an external cue identified which digit to retain. We used modified state updates and a dedicated readout to recover that digit after 4,096 tokens. The cue removed the need to identify its owner. Each stream retained 2 KiB of history.

The dedicated readout scored 8/80 before intervention and 80/80, 80/80 and 76/80 under the three interventions. In both perfect runs the readout could recover the digit before the question appeared. The original full-vocabulary output layer scored 0/80 throughout. All three interventions raised mean next-token loss on a small companion text sample, measured in bits per token.

# 7 Whole-book prediction and development examples

We paired each of the 100 PG-19 test books across checkpoints. The 2B scores come from an archived run on a different setup. Section 7.3 repeats the comparison on 24 further books with hardware and precision held fixed.

**Table 11.** PG-19 by target count. We sorted books by length after scoring and pooled losses within each quartile. Both checkpoints used 2 KiB of history. The change is 10B minus 2B, in bits per byte.

| Tokens per book | Source bytes | 2B BPB | 10B BPB | Change | Improved |
| --- | ---: | ---: | ---: | ---: | ---: |
| 5,060–53,806 | 2,125,883 | 3.04060 | 2.49293 | −0.54767 | 25 / 25 |
| 54,438–104,855 | 5,116,095 | 2.86407 | 2.41165 | −0.45242 | 25 / 25 |
| 107,262–171,159 | 8,987,579 | 2.74006 | 2.35974 | −0.38032 | 25 / 25 |
| 175,108–1,667,685 | 25,059,544 | 2.64058 | 2.29341 | −0.34718 | 25 / 25 |
| All books | 41,289,101 | 2.71052 | 2.33277 | −0.37775 | 100 / 100 |

## 7.1 Paired whole-book loss

Loss fell on every book. The pooled reduction was 13.94%, with a median change of −0.37387 BPB per book. Over 20,000 paired book resamples, the 95% interval for the pooled change was [−0.40429, −0.35546] BPB. Removing the longest book gave −0.37763 BPB.

## 7.2 Screening for training overlap

We searched all 166 files in the available training inventory for exact matches of 64 consecutive tokens. The files contain 10.91 billion stored tokens, including potentially unused tails. We screened the 100 test books and 70 additional documents from the PG-19 training split.

Two test books and one candidate matched. We inspected the first match in each of 235 book–file pairs. All 235 were runs of underscores, sometimes interspersed with spaces or line breaks. Later matches in the same pair went unexamined.

Removing the two test books with matches in a post hoc check gave 2.71128 BPB at 2B and 2.33339 at 10B. Loss fell on all 98 remaining books. Table 11 includes all 100. The screen detects exact spans within individual files. It misses paraphrases, spans across files and material absent from the inventory.

## 7.3 Paired results on 24 prescreened books

Before scoring either checkpoint, we fixed a list of 24 documents by 24 authors from the 70 candidates in the PG-19 training split. We checked metadata in a predetermined order and excluded 64-token matches with the inventory, test books or earlier selections. The panel contains 8,765,613 UTF-8 bytes and 3,160,561 targets.

We ran both checkpoints in BF16 on the same RTX 5070 Ti Laptop GPU. Pooled BPB fell from 2.72016 to 2.33394, a reduction of 14.20%. Loss fell on 24 of 24 documents. The difference was −0.38622 BPB, with a 95% interval from −0.41483 to −0.35853 over 20,000 paired bootstrap samples of documents. Each sample pools loss by source bytes. Both book panels come from PG-19.

## 7.4 Development examples from LAMBADA

We selected 1,624 examples from a previously examined OpenAI LAMBADA snapshot of 5,153 passages. Each target was a capitalized final word occurring exactly once earlier, at least 32 tokens before the end of the context. We divided examples by text hash into 341 for development and 1,283 for the paired comparison in Section 8 [26].

On the 341 development examples, 144 gaps were 32–63 tokens, 191 were 64–127 and six were at least 128. The 10B model generated up to 16 tokens greedily. A hit required the entire target at the start, followed by a word boundary or stop. Both controls kept the last 32 tokens. One item lacked a suitable replacement prefix.

**Table 12.** Development examples at 10B. The last column counts changes in the first prediction relative to full context.

| Context | Exact word | Changed first |
| --- | ---: | ---: |
| Full | 0 / 341 | — |
| Last 32 tokens | 0 / 341 | 90 / 341 |
| Replaced prefix | 0 / 340 | 93 / 340 |

In all three conditions every generated sequence diverged from the target at the first token.

## 7.5 What does a candidate list add?

Each list included the correct word among candidates from the passage. We trained an external selector with and without frozen Omega scores. We grouped examples by target spelling and evaluated each fold using a selector fitted on the other four.

**Table 13.** Choice among supplied words. The prefix score excludes word termination. The last two rows use five folds grouped by 297 target forms.

| Selection method | Correct |
| --- | ---: |
| Candidate prefix score | 74 / 341 |
| Position rule with fallback | 155 / 341 |
| Context features alone | 181 / 341 |
| Context and model scores | 183 / 341 |

Adding model scores changed 16 answers from incorrect to correct and 14 from correct to incorrect. The net change was +0.59 percentage points (paired 95% interval [−2.63, +3.68]). We resampled target forms with the fitted predictions held fixed.

The selector uses candidate strings, surrounding text and additional storage. We grouped folds by spelling because the snapshot lacked book identifiers. Passages from one book may therefore occur in multiple folds.

# 8 Paired final-word completion on reserved examples

Does the later checkpoint generate more of the specified words, and does it assign them higher probability when scored directly? We fixed full-context exact completion as the primary outcome. Controls and probability scores are secondary. Both checkpoints saw the same inputs and used their native output layer.

**Table 14.** Greedy completion on reserved LAMBADA examples. Counts show exact whole words and correct first target tokens at each checkpoint. The final columns count changes in the first prediction relative to full context at the same checkpoint.

| Context | Items | 2B word | 10B word | 2B first | 10B first | 2B changed | 10B changed |
| --- | ---: | ---: | ---: | ---: | ---: | ---: | ---: |
| Full | 1,283 | 0 | 1 | 5 | 4 | — | — |
| Last 32 tokens | 1,283 | 0 | 1 | 4 | 2 | 246 | 295 |
| Replaced prefix | 1,281 | 0 | 1 | 4 | 2 | 225 | 385 |

## 8.1 Inputs and scoring

The screen retained unpunctuated English words of 3–18 letters with an initial capital and no further capitals. Each had one earlier whole-word match. We counted intervening tokens from the end of that match. There were 532 gaps of 32–63 tokens, 734 of 64–127 and 17 of at least 128.

We began each passage with an empty state. Both checkpoints used BF16 on the same CPU with identical batch shapes. The generation process received only the inputs. We saved and froze both sets of outputs before scoring against the target labels. Each run used the same greedy rule as in Section 7, without candidate words.

We checked numerical variation on the 341 development items. The 10B CPU and GPU runs agreed on whole-word and first-token hit counts, but the first predictions differed on 12 full contexts, six truncated contexts and ten replaced prefixes. Table 14 compares checkpoints within one runtime.

The first control kept only the last 32 tokens. The second replaced the preceding text with an equal-length prefix from a different example that omitted the target. Two items lacked a suitable donor. Replacing the prefix creates an artificial join, which can itself change the prediction.

## 8.2 One exact completion

The 2B checkpoint missed all 1,283 words. The 10B checkpoint completed one, a change of +0.078 percentage points. A paired bootstrap over 836 target spellings gave a 95% interval of 0.000 to +0.241 points. With one hit, every positive bootstrap count comes from resampling that same item.

The hit came from the 32–63 token group. The 10B checkpoint produced the same word with full context, with the last 32 tokens alone and with a replacement prefix.

## 8.3 Scoring the correct word directly

After freezing the predictions, we scored each correct word under full context. For each target token we supplied the true preceding tokens. We included the leading space and excluded any following word boundary or stop. We checked the first prediction against the original run on every item.

**Table 15.** Negative log likelihood in nats. Token pooling divides total loss by 3,268 tokens. Item weighting averages the 1,283 within-item token means. The last row gives mean total loss per word.

| Unit | 2B | 10B | Change |
| --- | ---: | ---: | ---: |
| Per token | 5.15590 | 5.09378 | −0.06212 |
| Equal items | 5.54297 | 5.48757 | −0.05540 |
| Per word | 13.13288 | 12.97465 | −0.15823 |

The pooled change was −0.06212 nats per token (95% interval −0.11635 to −0.00672). Targets with more tokens weigh more in this estimate. With equal weight per item, the interval for the change included zero (−0.11517 to +0.00515). Loss fell on 684 items and rose on 599.

For both outcomes we drew 20,000 paired bootstrap samples of target spellings, retaining all examples of each sampled spelling. We report percentile intervals for 10B minus 2B. As in Section 7.5, the grouping captures shared spellings and leaves possible dependence within books unmodeled.

## 8.4 Sensitivity to the earlier text

Replacing the prefix changed the first prediction on 385 of 1,281 examples at 10B and 225 at 2B (Table 14). In both runs the set of correctly completed words stayed the same across the three conditions.

The longest gap in these passages was 211 tokens, compared with 4,096 in Section 6. In 1,266 of the 1,283 passages the earlier occurrence was 32–127 tokens away.

# 9 Cost and numerical checks

## 9.1 Timing one component of assisted recall

On an earlier panel of 72 groups, R17 passed 40 and R18 passed 43. R18 gained five and lost two (two-sided exact paired $p = 0.453$). The 95% interval for the difference was −2.78 to +11.11 percentage points. This panel differs from Table 9.

On the same 256 events and one CPU thread, the median of six warmed run means fell from 3.205 to 0.249 ms per event. The timing covers one decision in the assisted system. It excludes the rest of the model.

## 9.2 Numerical agreement across runtimes

At the 5B stage on a two-thread Ryzen 9 8945HX CPU, FP32 ONNX Runtime and PyTorch agreed on the top token at 32/32 single-stream and 128/128 four-stream positions. In a separate 947-target comparison, FP32 carry (4,096 B) gave 1.575621 BPB and BF16 carry (2,048 B) gave 1.575589 BPB. Top tokens matched at 946/947 positions. Computation inside the step remained FP32 [15].

A third comparison interleaved two ONNX exports on identical inputs. Median single-stream step time fell from 143.85 to 61.57 ms, and four-stream batch time from 212.47 to 90.47 ms, across 48 warmed steps each. At the 947 positions tested, the two exports agreed bit for bit on the full vocabulary scores and all 969,728 BF16 state elements [4].

## 9.3 Decode throughput and concurrency

At the 5B milestone, a mixed INT8/FP32 run reached 1,994.6 output tokens/s on one RTX PRO 6000 Blackwell Server Edition. Three BF16 measurements on the same GPU had a median of 1,452.0 tokens/s. These measurements apply to decoding on that configuration [5, 6, 9].

**Table 16.** Synchronous decode latency under distinct workloads.

| Workload | Measurement | Scope |
| --- | ---: | --- |
| 1,024 streams, register on | p50 18.4–18.5 ms | whole batch step, 12 GB laptop GPU |
| 8,192 streams, native | median 135.3 ms | copied prefill, 16 synchronous steps |
| 8,192 streams, register on | median 150.2 ms | 2 KiB model + 2 KiB register/stream |

The 1,024-stream test prefilled distinct sessions, replacing one quarter between continuations. Peak CUDA allocation with the register was 3.225 GiB. The 8,192-stream test measured decoding after copying a prefilled state. Peak memory and timing depend on the workload [1, 5, 6, 23].

# 10 Discussion and conclusion

## 10.1 Prediction across training stages and models

From 2B to 10B, pooled BPB fell by 13.94% on the 100 test books and by 14.20% on the 24 screened books. Loss fell on every book in both panels. At intermediate checkpoints, the 12-passage panel showed a small reversal from 5B to 6B (+0.00704 BPB, with a paired interval spanning zero).

Omega had lower pooled BPB than each other model in all three runs on the 192 new documents. Against RWKV-7 it had lower mean loss on 157 documents. On Devil’s Ford, Omega averaged 3.1908 BPB and RWKV-7 averaged 3.2045. Omega had lower continuous BPB on two seeds and higher BPB on one. This comparison covers one book.

At 80 million parameters (Table C3), the earlier revision reduced book BPB from 3.4557 to 3.3295 and assisted accuracy from 30.53% to 29.54%.

## 10.2 Memory and throughput

The small Omega retained 512 B per stream. The Transformer retained 100.9 MiB at the end of the same book. The peak during continuous reading was 50.167 MiB for Omega, just 17 KiB below GLA.

At 32 streams, GLA led the one-token forward test and the Transformer led the 128-token block test. The rates measure forward passes on supplied inputs (Appendix C).

## 10.3 From a change in scores to an exact answer

The six models produced three full-vocabulary hits, all on the same passage. All three survived a change of earlier context. With candidates, Gated DeltaNet scored 28.35% and Omega scored 27.20%.

For Omega-1B on the 1,283 reserved passages, pooled target loss fell by 0.06212 nats per token (Table 15). With equal weight per passage, the interval for the difference included zero. The later checkpoint completed one additional word. The last 32 tokens sufficed for that answer. Adding model scores to a separate candidate selector changed the net count by two on 341 development items (Table 13).

Changing a digit 4,096 tokens before the query shifted the native output distribution in all 144 pairs. The native model answered both versions correctly in 0/144 pairs, compared with 112/144 for the system with explicit records. At the same 2 KiB per stream, the assisted system also answered all 36 questions correctly in 56 of 72 groups.

## Appendix A. Recomputing the passage comparison

Table A1 contains sufficient statistics for the three native CPU BF16 runs. Each row uses one identical target passage. We matched book identity, byte count and target digest across all runs. Sum one loss column and divide by $2{,}956 \times \ln 2$ to reproduce Table 3. Losses are rounded to five decimals.

**Table A1.** Per-book summed negative log likelihood in nats. Row numbers follow the fixed panel order.

| Passage | Target bytes | 2B-stage NLL | 5B-stage NLL | 6B-stage NLL |
|---|---:|---:|---:|---:|
| 1 | 230 | 323.72519 | 305.30551 | 311.58945 |
| 2 | 249 | 261.89737 | 244.23941 | 243.10150 |
| 3 | 249 | 253.29486 | 242.71109 | 245.67278 |
| 4 | 260 | 271.60602 | 251.89497 | 245.81136 |
| 5 | 272 | 301.74219 | 284.56259 | 287.05042 |
| 6 | 253 | 260.65289 | 245.22649 | 244.75916 |
| 7 | 240 | 288.75528 | 265.60620 | 268.93811 |
| 8 | 246 | 407.03775 | 380.90057 | 392.84189 |
| 9 | 217 | 190.85028 | 190.99440 | 191.90033 |
| 10 | 250 | 319.98499 | 300.73056 | 303.27975 |
| 11 | 235 | 271.71481 | 258.89880 | 252.10104 |
| 12 | 255 | 267.76428 | 256.93094 | 255.38480 |
| Total | 2,956 | 3419.02591 | 3228.00154 | 3242.43057 |

## Appendix B. Selection and paired prediction estimates

All six families used an 8,192-token vocabulary and identical initial input and output matrices within each seed. We used 512 batches of eight 128-target windows in the same order. Each system had a shared 32 KiB training-frequency table outside its per-stream state.

We ranked 24 runs per family on seed 41011 by the unweighted mean of three domain BPB values on 384 development windows. We repeated the top two settings on seeds 41017 and 41023 and selected the lower three-seed mean. Omega and RWKV-7 retained their frozen selections. The other four families used the RWKV-7 grid. Omega had its own grid. Historical search budgets differed.

**Table B1.** The six selected configurations by seed. The document and book columns give pooled BPB. Hits and assisted accuracy use 1,283 passages. Each row describes one trained model.

| Family | Seed | New BPB | Prior 192 | Prior 102 | Continuous | Reset | Hits | Assisted % |
|---|---:|---:|---:|---:|---:|---:|---:|---:|
| Omega | 41011 | 2.61688 | 2.57309 | 2.34784 | 3.20630 | 3.23004 | 0 | 26.81 |
| | 41017 | 2.60545 | 2.55536 | 2.33754 | 3.22549 | 3.24519 | 0 | 26.34 |
| | 41023 | 2.61383 | 2.56933 | 2.34506 | 3.14051 | 3.16386 | 0 | 28.45 |
| Transformer | 41011 | 2.81099 | 2.75973 | 2.57730 | 3.43806 | 3.42648 | 0 | 27.98 |
| | 41017 | 2.85389 | 2.80683 | 2.64484 | 3.72863 | 3.52322 | 0 | 27.75 |
| | 41023 | 2.84517 | 2.80550 | 2.62110 | 3.55037 | 3.45372 | 0 | 26.66 |
| Mamba-2 | 41011 | 2.72915 | 2.68459 | 2.49490 | 3.25056 | 3.26174 | 0 | 28.45 |
| | 41017 | 2.74507 | 2.69406 | 2.50274 | 3.23459 | 3.25912 | 0 | 27.36 |
| | 41023 | 2.74065 | 2.68561 | 2.50327 | 3.28563 | 3.29879 | 1 | 27.98 |
| RWKV-7 | 41011 | 2.64808 | 2.59705 | 2.38788 | 3.19953 | 3.22052 | 0 | 29.07 |
| | 41017 | 2.66348 | 2.61242 | 2.39483 | 3.24048 | 3.25256 | 1 | 26.11 |
| | 41023 | 2.64804 | 2.60209 | 2.39358 | 3.17362 | 3.20876 | 1 | 29.15 |
| GLA | 41011 | 2.82057 | 2.77040 | 2.58795 | 3.37477 | 3.39001 | 0 | 27.83 |
| | 41017 | 2.82191 | 2.77251 | 2.59316 | 3.34487 | 3.35652 | 0 | 28.53 |
| | 41023 | 2.82487 | 2.77715 | 2.59836 | 3.35314 | 3.36693 | 0 | 28.53 |
| Gated ΔNet | 41011 | 2.76635 | 2.71896 | 2.52381 | 3.26936 | 3.27905 | 0 | 28.76 |
| | 41017 | 2.77517 | 2.71922 | 2.52919 | 3.31523 | 3.32103 | 0 | 27.75 |
| | 41023 | 2.76530 | 2.71757 | 2.51750 | 3.29403 | 3.30010 | 0 | 28.53 |

Windows came from TinyStories, FineWeb-2 (Chinese) and FineWeb-Edu (English). Target eight-grams had no exact matches in the 4,096 training windows, development, replays or earlier windows on this panel.

**Table B2.** Primary BPB contrasts, Omega minus each reference. The last column counts documents on which Omega had lower mean loss. The 99% intervals use a Bonferroni correction for the five comparisons.

| Reference | Difference | Paired 95% interval | Paired 99% interval | Lower / 192 |
|---|---:|---:|---:|---:|
| Transformer | −0.22463 | [−0.23719, −0.21242] | [−0.24084, −0.20839] | 189 |
| Mamba-2 | −0.12623 | [−0.13545, −0.11688] | [−0.13837, −0.11433] | 189 |
| RWKV-7 | −0.04115 | [−0.04820, −0.03414] | [−0.05048, −0.03207] | 157 |
| GLA | −0.21040 | [−0.22293, −0.19800] | [−0.22698, −0.19425] | 191 |
| Gated ΔNet | −0.15689 | [−0.16802, −0.14575] | [−0.17157, −0.14231] | 191 |

We averaged losses over seeds by document. We resampled documents 10,000 times within domains, pairing models. Each draw pooled the sampled bits and bytes. Percentile intervals condition on the seeds. The two replays cover 37,847 and 20,630 bytes.

## Appendix C. Streaming, completion and scale controls

We used a Llama-style causal decoder and Mamba-2 from Transformers. The RWKV-7 implementation used the FLA 0.6.0 reference recurrence without Triton. FLA flags possible differences from the official implementation. We checked recurrent outputs and gradients against the library reference. Our GLA and Gated DeltaNet blocks also matched their reference recurrences on checks of outputs, gradients and final states [20, 29, 30].

**Table C1.** Forward tokens/s at four batch sizes, first for one-token steps (left four columns), then for blocks of 128 tokens (right four). All models returned scores for the full vocabulary.

| Family | Step 1 | Step 4 | Step 16 | Step 32 | Block 1 | Block 4 | Block 16 | Block 32 |
|---|---:|---:|---:|---:|---:|---:|---:|---:|
| Omega | 267 | 1,145 | 4,824 | 8,147 | 20,460 | 85,387 | 295,288 | 491,510 |
| Transformer | 212 | 895 | 3,469 | 6,683 | 22,933 | 93,490 | 163,483 | 666,873 |
| Mamba-2 | 131 | 527 | 2,051 | 3,931 | 8,532 | 32,950 | 126,208 | 178,495 |
| RWKV-7 | 216 | 524 | 2,130 | 3,849 | 2,091 | 4,012 | 17,326 | 37,092 |
| GLA | 318 | 1,507 | 5,228 | 10,279 | 18,609 | 74,723 | 277,906 | 528,468 |
| Gated ΔNet | 225 | 964 | 3,189 | 6,817 | 11,725 | 48,195 | 109,742 | 350,862 |

Each model produced the same sequence of scores up to numerical tolerance when we split a 385-token input into blocks of 128, 128, 128 and one token. Across 18 checkpoints, the largest absolute logit discrepancy was below 0.000006.

The FP32 runs used seed 41011 on an RTX 5070 Ti Laptop GPU with TF32 disabled. After a prefix of 128 tokens we timed a 128-token block and 16 one-token steps on supplied inputs. We used the median of five timed runs after warm-up. The 32-stream peak covers both timed operations. Throughput depends on the implementation and device.

**Table C2.** LAMBADA target-sequence matches, summed over three seeds. Conditions A and B each use 1,283 passages, C uses 1,281. Distinct A counts unique passages matched at least once with the full vocabulary.

| Family | Full A | Full B | Full C | Lists A | Lists B | Lists C | Distinct A |
|---|---:|---:|---:|---:|---:|---:|---:|
| Omega | 0 | 0 | 0 | 1047 | 0 | 3 | 0 |
| Transformer | 0 | 0 | 0 | 1057 | 0 | 3 | 0 |
| Mamba-2 | 1 | 1 | 1 | 1075 | 0 | 3 | 1 |
| RWKV-7 | 2 | 1 | 2 | 1082 | 0 | 3 | 1 |
| GLA | 0 | 0 | 0 | 1089 | 0 | 4 | 0 |
| Gated ΔNet | 0 | 0 | 0 | 1091 | 0 | 3 | 0 |

A supplies the passage. B keeps only the last 32 tokens. C replaces the earlier context while preserving that suffix. The assisted rule restricts each step to continuations of capitalized words in the supplied context. All A lists contained the answer. A shorter or altered passage can remove candidates, so the assisted contrast includes changes in availability [26].

The three full-vocabulary hits in A came from a single passage. RWKV-7 matched it on two seeds and Mamba-2 on one. All three hits survived replacement of the earlier context. On the 1,281 passages shared by A, B and C, no model recorded a hit unique to A.

**Table C3.** Earlier Omega variants. Within each size the variants shared initial weights and saw 524,288 targets. Window loss uses the 102 replay windows. Each entry averages three seeds.

| Omega variant | Parameters | Window loss | Book BPB | State / stream | Assisted (%) |
|---|---:|---:|---:|---:|---:|
| Original | 2,556,160 | 6.9669 | 3.7727 | 512 B | 16.63 |
| Revised | 2,556,160 | 6.2326 | 3.4152 | 512 B | 27.07 |
| Original | 80,037,888 | 5.8295 | 3.4557 | 4 KiB | 30.53 |
| Revised | 80,037,888 | 5.3221 | 3.3295 | 4 KiB | 29.54 |

At 80,037,888 parameters, the revised model reduced window loss by 0.5075 nats/token (paired 95% interval $[-0.5506, -0.4652]$) and reduced continuous book loss by 3.65%. Its candidate-assisted accuracy was lower in all three runs. Both versions scored zero full-vocabulary hits on the 1,283 passages.

**Table C4.** Continuous minus reset loss on nested prefixes of Devil’s Ford, in nats/token averaged across seeds. Negative values favor continuous reading. The prefixes overlap.

| Targets | Omega | Transformer | Mamba-2 | RWKV-7 | GLA | Gated ΔNet |
| --- | ---: | ---: | ---: | ---: | ---: | ---: |
| 512 | −0.0097 | +0.0004 | −0.0248 | −0.0358 | −0.0080 | −0.0168 |
| 2,048 | −0.0364 | +0.0807 | −0.0295 | −0.0408 | −0.0276 | −0.0120 |
| 4,096 | −0.0397 | +0.0608 | −0.0324 | −0.0466 | −0.0240 | −0.0123 |
| 8,192 | −0.0441 | +0.0965 | −0.0326 | −0.0479 | −0.0280 | −0.0132 |
| 16,384 | −0.0442 | +0.1667 | −0.0320 | −0.0458 | −0.0283 | −0.0146 |
| 32,768 | −0.0433 | +0.1872 | −0.0315 | −0.0431 | −0.0263 | −0.0141 |
| 51,669 | −0.0436 | +0.2046 | −0.0319 | −0.0445 | −0.0265 | −0.0141 |

### Data and implementation availability

Table 2 uses a common target sequence. Earlier reports evaluated available checkpoints with different training histories [1, 16, 17, 18, 19, 23].

The public toolkit covers selected earlier results on book prediction, compression and memory transplants. Appendices B and C report aggregate small-model results. Model code, private weights and prompts are excluded [7].

Research index · Results repository · Evaluation dataset · Benchmark files · Report a reproduction · Evaluation series

### Use of generative AI

Generative AI tools were used to generate the synthetic questions and assist with evaluation, analysis, and manuscript drafting and refinement.